%% file: main.tex
\documentclass[10pt,twocolumn,letterpaper]{article}

\usepackage[pagenumbers]{cvpr}      

\usepackage{colortbl} 

\definecolor{cvprblue}{rgb}{0.21,0.49,0.74}

\usepackage{multirow} 
\usepackage{wrapfig}  

 \definecolor{rankone}{HTML}{7FB6E0}
  \definecolor{ranktwo}{HTML}{B3D5EF}
  \definecolor{rankthree}{HTML}{E0EFF9}

\usepackage[pagebackref,breaklinks,colorlinks,allcolors=cvprblue]{hyperref}

\def\confName{}
\def\confYear{}

\title{WorldState: Scalable Implicit Memory for Interactive Video World Models}

\author{\bfseries Wenbo Nie$^{1}$, Xuanyang Zhang$^{2\dagger}$, Lehan He$^{1}$, Wei Cheng$^{2}$, 
\bfseries
Xianfang Zeng$^{2}$, Gang Yu$^{2}$, Lv Sheng$^{1\ddagger}$ \\[6pt]
\normalfont $^{1}$Beihang University \quad $^{2}$Stepfun \\[3pt]
\small \href{mailto:ZY2621122@buaa.edu.cn}
{\textcolor{black}{\texttt{nwb1018@buaa.edu.cn}
}}
}

\begin{document}

\maketitle

\begingroup
\renewcommand{\thefootnote}{\fnsymbol{footnote}}
\footnotetext[2]{Project Lead}
\footnotetext[3]{Corresponding author.}
\endgroup

\input{sec/0_abstract}    
\input{sec/1_intro}

\input{sec/2_formatting}
\input{sec/3_finalcopy}

\input{sec/conclusion}
{
    \small
    \bibliographystyle{ieeenat_fullname}
    \bibliography{main}
}

\input{sec/X_suppl}
\end{document}

%% file: sec/0_abstract.tex
\begin{abstract}
Interactive video world models generate videos conditioned on user inputs and camera movements. Long-horizon interaction requires these models to preserve previously generated environments and recover historically consistent content during spatial revisits. Explicit memories either require growing storage and retrieval or rely on potentially inaccurate geometric estimates. Recurrent linear memory offers a compact alternative but suffers from imbalanced frame-wise updates and fixed capacity: spatial normalization weakens erasure relative to writing, while a single state cannot scale with video length, forcing a growing amount of historical information to compete for limited memory capacity. To address these limitations, we propose \textbf{WorldState}, a scalable implicit memory model built upon a hybrid attention backbone. WorldState decouples memory erasing and writing for fine-grained memory editing and uniformly organizes history into a logarithmically growing set of temporally isolated states. Completed historical states remain subject to channel-wise decay but are excluded from subsequent erasure and writing, preserving separately addressable historical
components. Context-aware memory routing further retrieves relevant historical states according to the current generation context. Extensive experiments demonstrate that WorldState substantially improves long-term memory retention and spatial revisit consistency while maintaining scalable long-horizon generation efficiency, enabling high-fidelity and spatially coherent video generation over extended interaction horizons.
\textbf{Project Page:} \url{https://ieen0.github.io/World-state/}.
\end{abstract}

%% file: sec/1_intro.tex
\section{Introduction}
\label{into}
Recent advances in video generation~\citep{cogvideo,ltx2,wan} have enabled interactive video world models that generate visual observations conditioned on user inputs and camera movements, supporting applications in autonomous driving simulation~\citep{autodr,drivingscenes,gaauto}, embodied intelligence~\citep{fastwam}, and interactive gaming~\citep{valevski2025diffusionmodelsrealtimegame,yu2025gamefactorycreatingnewgames}. Over long interaction horizons, these models must preserve information about previously explored environments so that revisited regions remain consistent in appearance  and spatial structure. Scalable storage and retrieval of long-term spatial information is therefore a central challenge for interactive video world models.

\begin{figure*}
    \centering
    \includegraphics[width=\linewidth]{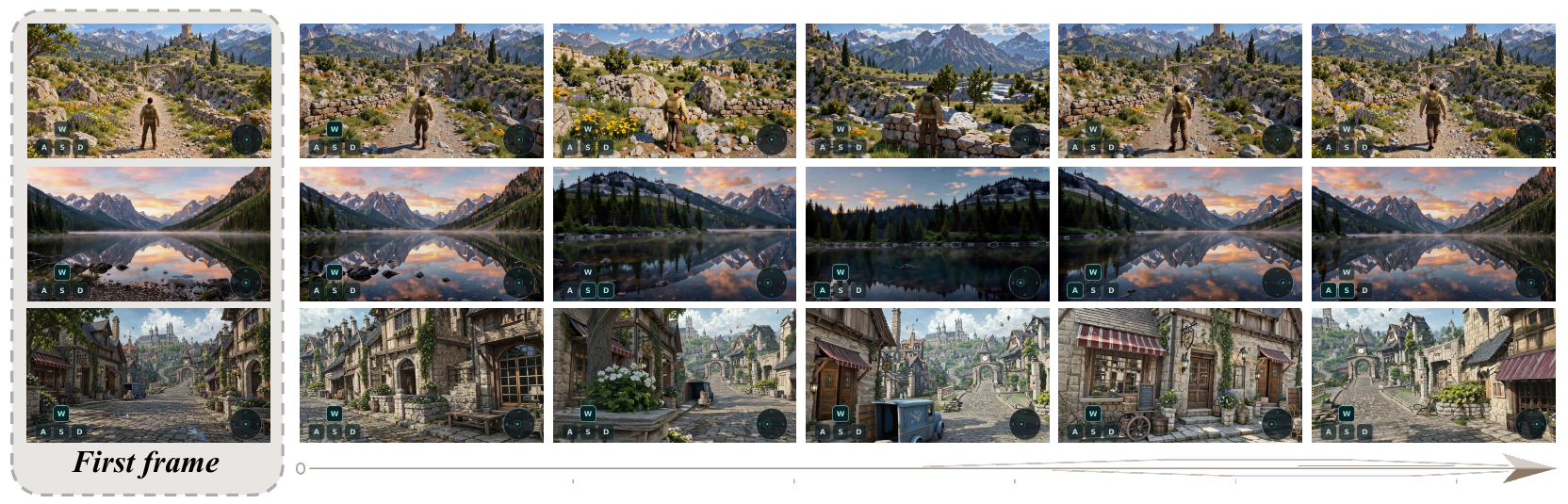}
    \caption{\textbf{Long-horizon interactive world simulation by WorldState via implicit memory.} WorldState preserves historical scenes through temporally isolated recurrent states and dynamically retrieves relevant memories based on the current context. This allows the model to maintain natural dynamics and responsive interaction while preserving stable scene structure and visual consistency over long-horizon exploration and spatial revisits.}
    \label{fig:teaser}
    \vspace{-12pt}

\end{figure*}
Existing video world models primarily leverage historical information through either explicit or implicit memory. Explicit memory preserves historical frames or 3D spatial representations for subsequent generation~\citep{lingbot,lingbot2,cam,worldmem,memlearner,spatia,vmem}. However, frame-based methods are often restricted to limited contexts due to computational costs, making long-range consistency difficult to maintain, while 3D-based methods rely on depth and camera pose estimation, whose errors may accumulate during continual updates. In contrast, implicit memory~\citep{moc,framepack,mirage} compresses history into internal model states without maintaining an ever-growing history cache~\citep{gimworld,worldweaver,tttvideo,videossm,sanawm}. In particular, recurrent linear attention enables linear-time sequence modeling, providing an efficient foundation for long-horizon generation. Recent large language models, such as Kimi K3~\citep{k3,gdn2} and Qwen3-Next~\citep{qwen}, further combine linear and full attention to balance long-context efficiency with precise information access. This raises a natural question: \textit{can efficient implicit recurrent states address the more challenging problem of long-term spatial revisitation in interactive video world models?}

Recurrent linear memory faces two limitations in long-horizon video generation. In the standard Gated DeltaNet (GDN)~\citep{gdn}  formulation used for frame-wise video recurrence, a shared update gate controls both memory erasure and writing. Spatial-token normalization further introduces an asymmetric scaling between these operations: erasure depends quadratically on the key magnitude, whereas writing depends on it linearly. Effective erasure is therefore weakened relative to writing, making outdated associations difficult to remove selectively~\citep{redeltathink}. The model consequently relies more heavily on global decay, which indiscriminately attenuates historical information. An additional limitation stems from representing the entire history with a single fixed-capacity state. As the sequence grows, old and new information increasingly compete for limited capacity, causing distant memories to be disrupted by subsequent writes.

Based on this analysis, we propose \textbf{WorldState}, which redesigns recurrent linear memory along three key dimensions: memory editing, preservation, and retrieval. First, we decouple erasing from writing and introduce channel-wise decay to frame-wise video recurrence, enabling finer-grained control over memory updates. We further expand the single state into a logarithmically growing set of temporally isolated states and uniformly distribute historical observations among them. Once a state is completed, it retains channel-wise decay but is excluded from subsequent erasure and writing. This decay-only historical update prevents later observations from directly overwriting completed memories while
preserving adaptive forgetting. Our uniform allocation does not determine the importance of historical observations solely by their temporal distance. To avoid cross-period interference caused by indiscriminately aggregating all states, we further introduce context-aware memory routing, which dynamically adjusts the read weights of different historical states according to the current observation and selectively retrieves information relevant to the current scene. As illustrated in Fig.~\ref{fig:teaser}, WorldState transforms a single continuously overwritten recurrent state into a scalable implicit memory that supports flexible editing, long-term preservation, and selective retrieval. Extensive experiments demonstrate that WorldState maintains high generation efficiency and visual quality while achieving superior or competitive performance against strong baselines on SANA-Bench~\citep{sanawm} and RealEstate10K~\citep{realestate10k}.

Our main contributions are as follows:
\begin{itemize}
    \item We introduce a decoupled memory editing mechanism that uses independent erase and write gates and channel-wise decay to separately control the removal of historical information and the incorporation of new content.
    \item We develop a scalable implicit memory architecture that organizes history into logarithmically growing, temporally isolated states and dynamically routes relevant historical states according to the current context, enabling long-term preservation and selective retrieval during spatial revisits.
    \item Extensive experiments demonstrate that WorldState substantially improves long-term memory retention and spatial revisit consistency while maintaining competitive generation efficiency and visual quality.
\end{itemize}

%% file: sec/2_formatting.tex
\section{Related Work}
\subsection{Video World Models}
Video world models~\citep{abot,inspatio} aim to predict and simulate future visual states from historical observations and control signals such as actions, camera trajectories, or user inputs. With the development of diffusion~\citep{videopd,cocodiff} and video generation models~\citep{flowmatching,ltx2,cogvideo}, this line of research has progressed from short-horizon video prediction toward autoregressive and interactive generation, with applications in games, autonomous driving, and embodied simulation~\citep{yume1.5,HYworld1,HYworld2,lingbot2}. Diffusion Transformers (DiTs) are widely adopted as backbones in recent video generation models~\citep{dit}, yet their standard full attention scales quadratically with sequence length, making long-horizon interaction prohibitively expensive. To improve scalability, recent work has explored sliding-window attention, autoregressive block-wise generation, cache compression and linear attention~\citep{sanavideo,sanavideo2,videossm}. Despite these advances in generation length and efficiency, maintaining distant history and consistent world states under long interactions, large camera motions~\citep{ucpe}, and spatial revisits remains a major challenge.
\subsection{Memory in Long Video Generation}
Memory is essential for maintaining long-term consistency and supporting spatial revisits in interactive world models. Existing approaches can be broadly categorized into explicit and implicit memory. Explicit methods directly preserve historical frames~\citep{mxg3,cam,worldmem,memlearner,worldplay}, KV features~\citep{memflow}, or structured spatial representations such as 3D point clouds~\citep{spatia,lyra2,memoryforcing} and surfels~\citep{vmem} constructed from depth and camera poses. These memories can be reused through retrieval, field-of-view (FOV) overlap, or geometric projection, providing direct access to past observations and strong multi-view consistency. However, they often rely on accurate geometric estimation, while their storage and retrieval costs may increase with generation length.

To reduce the cost of long-term memory, another line of work adopts compressed or recurrent implicit memory~\citep{gimworld,huang2026cinesceneimplicit3deffective,infinitewm}, including temporal packing~\citep{framepack}, learned memory compressors~\citep{worldweaver} and linear attention~\citep{videossm,tttvideo,statespacevideoworld,statespace}. These methods summarize growing histories into compact representations without requiring explicit 3D structures, offering better computational and memory efficiency. Nevertheless, finite context windows inevitably discard distant observations, while fixed-capacity recurrent states must continuously absorb new information, making remote memories vulnerable to overwriting and interference~\citep{loglinear}. In recurrent linear attention, Kimi Delta Attention (KDA)~\cite{kda} employs channel-wise decay to learn distinct memory retention timescales while sharing a single gate for erasure and writing. Gated DeltaNet-2~\cite{gdn2} further introduces separate channel-wise erase and write gates. While these methods operate on individual text tokens, frame-wise memory updates in video world models involve numerous spatial tokens, where spatial normalization affects erasure and writing differently.

For historical memory organization, Log-Linear Attention~\cite{loglinear} maintains hierarchical recurrent summaries with progressively coarser temporal resolutions for older history, enabling logarithmic memory growth. However, in spatial revisit tasks, the relevance of past observations depends on the current generation context and need not decrease with temporal distance.  Our work follows the implicit-memory paradigm and focuses on improving how long-term history is edited, preserved, and accessed for long-horizon generation and spatial revisits in interactive world models.
\section{Method}
\label{sec:method}

\subsection{Preliminary}
\label{sec:prelim}
Interactive video world models need to continuously maintain historical states during generation. In SANA-WM~\citep{sanawm}, each linear-attention head maintains a recurrent state $\mathbf{S}_t \in \mathbb{R}^{D\times D}$, which is updated by a gated delta rule:
\begin{equation}
\mathbf{S}_t
=
\mathbf{S}_{t-1}\mathbf{M}_t+\mathbf{U}_t,
\label{eq:gdn}
\end{equation}
where the state-transition and write terms are given by
\begin{equation}
\mathbf{M}_t
=
\gamma_t\bigl(
\mathbf{I}
-
\hat{\mathbf{K}}_t\boldsymbol{\beta}_t\hat{\mathbf{K}}_t^\top
\bigr),
\quad
\mathbf{U}_t
=
\mathbf{V}_t\boldsymbol{\beta}_t\hat{\mathbf{K}}_t^\top.
\label{eq:gdn_update_terms}
\end{equation}

Here, $\gamma_t$ is a frame-level decay factor, and $\boldsymbol{\beta}_t$ denotes the per-token update gate. A key limitation of this formulation is that $\boldsymbol{\beta}_t$ simultaneously controls the erasure of old information and the writing of new content, preventing the two operations from being adjusted independently.

In SANA-WM, the keys are further rescaled as
\begin{equation}
\hat{\mathbf{K}}_t
=
c\,\bar{\mathbf{K}}_t,
\qquad
c=(DS)^{-1/2},
\label{eq:keyscale}
\end{equation}
where $D$ is the head dimension and $S$ is the number of spatial tokens per frame. The erasure term depends quadratically on the key magnitude, whereas the write term depends only linearly on it. This rescaling therefore introduces factors of $c^2$ and $c$ into the erasure and write terms, respectively~\citep{redeltathink}. Despite these different scaling relationships, the two operations still share a single update gate, limiting their independent adjustment.

In addition, the global decay factor $\gamma_t$ applies uniform decay to the entire memory state. As the sequence grows, distant information may be disrupted by subsequent writes or gradually weakened by continued decay, posing challenges to historical information retention during long-horizon spatial revisits.

\begin{figure*}[!t]
    \centering
    \includegraphics[width=\linewidth]{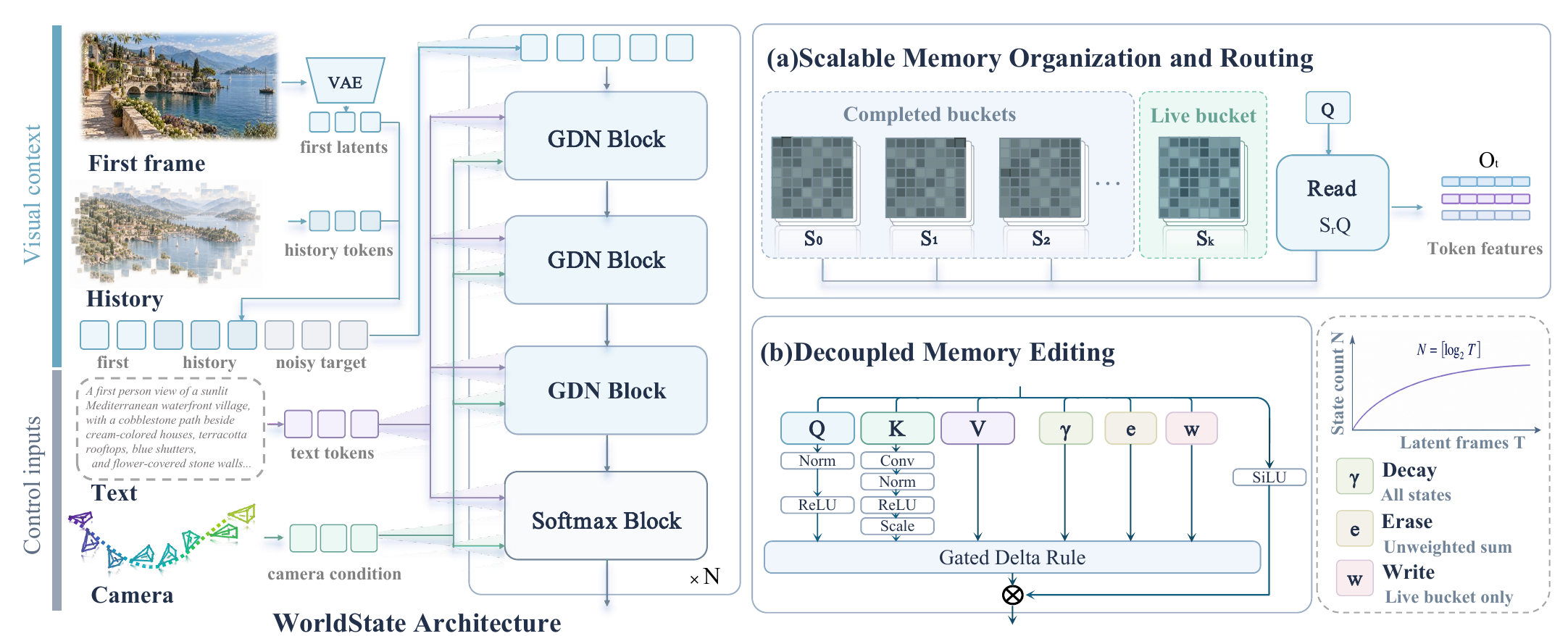}
    \caption{\textbf{Overview of WorldState architecture.}
\textbf{(a) Scalable memory organization and routing:} History is uniformly partitioned into logarithmically growing temporal states, with context-aware routing for memory retrieval.
 \textbf{(b) Decoupled memory editing:} Independent erase and write gates with channel-wise decay enable fine-grained recurrent memory updates.}
    \label{fig:framework}
\vspace{-12pt}

\end{figure*}

\subsection{Decoupled Memory Editing}
\label{sec:decouple}

As shown in Eq.~\ref {eq:gdn}, $\mathbf{M}_t$ controls the retention and erasure of the previous state, while $\mathbf{U}_t$ writes new information from the current frame into memory. In the original formulation, both operations share the same gate $\boldsymbol{\beta}_t$, coupling erasure and writing to the same update strength. However, these two operations correspond to fundamentally different memory-editing decisions: erasure acts on the key side to determine which existing memory associations should be removed, whereas writing acts on the value side to determine which new content should be injected into the state. Sharing a single gate therefore unnecessarily restricts the flexibility of recurrent memory editing.

We decouple the shared gate into an erase gate $\mathbf{e}_t$ and a write gate $\mathbf{w}_t$, which independently control the removal of old information and the injection of new content (Fig.~\ref{fig:framework}(b)). This decoupling enables independent adjustment of erasure and writing while retaining the original normalization-induced scaling factors. Meanwhile, the original frame-level scalar decay applies a uniform forgetting rate to all memory channels and therefore cannot accommodate their different retention requirements. We further extend it to a channel-wise decay vector $\boldsymbol{\gamma}_t$, whose corresponding diagonal decay matrix $\mathbf D_t=\operatorname{Diag}(\boldsymbol{\gamma}_t)$ allows individual memory channels to learn distinct temporal scales for finer-grained retention and forgetting.
Keeping the original recurrent formulation unchanged, we redefine the
state-transition and write terms as
\begin{equation}
\mathbf M_t
=
\mathbf D_t
\bigl[\mathbf I-
(\mathbf e_t\odot\hat{\mathbf K}_t)\hat{\mathbf K}_t^\top\bigr],
\hspace{0.1em}
\mathbf U_t
=
(\mathbf w_t\odot\mathbf V_t)\hat{\mathbf K}_t^\top.
\label{eq:decoupled_update_terms}
\end{equation}

Here, $\odot$ denotes element-wise multiplication. The erase gate selectively modulates historical associations along the key dimension, while the write gate controls which new information is injected along the value dimension. Together with channel-wise decay, this formulation provides finer-grained control over memory retention, erasure, and writing, enabling more flexible and precise memory editing.

\begin{table*}[!t]
\centering
\fontsize{8.8pt}{9.6pt}\selectfont

\setlength{\tabcolsep}{4pt}
\renewcommand{\arraystretch}{1.08}

\setlength{\heavyrulewidth}{1.2pt}
\setlength{\lightrulewidth}{0.5pt}
\setlength{\cmidrulewidth}{0.5pt}
\caption{Quantitative comparison of long-term revisit consistency and inference efficiency on the SANA 1-min benchmark. Mem. denotes peak GPU memory usage
in GB, and Tput. denotes throughput in videos per hour.}
\begin{tabular}{lcc|ccc|ccc|cc}
\toprule
\multirow{2}{*}{\textbf{Method}}
& \multirow{2}{*}{\textbf{Res}}
& \multirow{2}{*}{\textbf{\#G}}
& \multicolumn{3}{c|}{\textbf{Simple-Trajectory}}
& \multicolumn{3}{c|}{\textbf{Hard-Trajectory}}
& \multicolumn{2}{c}{\textbf{Efficiency}} \\
\cmidrule(lr){4-6}
\cmidrule(lr){7-9}
\cmidrule(l){10-11}

& & & 
PSNR$\uparrow$ & SSIM$\uparrow$ & LPIPS$\downarrow$ &
PSNR$\uparrow$ & SSIM$\uparrow$ & LPIPS$\downarrow$ &
Mem$\downarrow$ & Tput$\uparrow$ \\
\midrule
Gen3C
& \textbf{720p} & 1
& 15.460 & \cellcolor{rankthree}0.3918 &0.4349
& 14.620 & 0.3397 &0.4836
& \cellcolor{rankthree}60.59 & 5.83 \\

Spatia
& \textbf{720p} & 1
& \cellcolor{rankthree}15.750 & \cellcolor{ranktwo}0.3971 &\cellcolor{rankthree}0.4204
& 14.880 & \cellcolor{rankthree}0.3599 &\cellcolor{rankthree}0.4652
& 75.10 & 4.26 \\

Infinite-World
 & 480p & 1
& 12.380 & 0.2540&0.5930
& 12.100 & 0.2463&0.6007
& 61.04 &6.37  \\

Matrix-Game 3.0
 & \textbf{720p} & 8
& 11.520 & 0.3086&0.5509
& 12.500 & 0.3352&0.5066
& 130.08 & 3.67  \\

SANA-WM
 & \textbf{720p} & 1
& 14.270 & 0.3411&0.4617
& 14.330 & 0.3355&0.4759
&\cellcolor{rankone}42.2 & \cellcolor{rankone}25.5 \\

SANA-WM + refiner
& \textbf{720p} & 1
& 14.710 & 0.3000&0.4720
& \cellcolor{rankthree}14.930 & 0.3109&0.4662
& 66.5  & \cellcolor{rankthree}23.3 \\

WorldState 
 & \textbf{720p} & 1
& \cellcolor{rankone}16.760 & \cellcolor{rankone}0.4145&\cellcolor{rankone}0.3439
& \cellcolor{ranktwo}16.250 &\cellcolor{rankone} 0.3942&\cellcolor{rankone}0.3637
& \cellcolor{ranktwo}49.1 &\cellcolor{ranktwo} 23.7 \\

WorldState + refiner
& \textbf{720p} & 1
& \cellcolor{ranktwo}16.390 & 0.3653&\cellcolor{ranktwo}0.3798
& \cellcolor{rankone}16.420 & \cellcolor{ranktwo}0.3705&\cellcolor{ranktwo}0.3690
& 73.2 & 21.3 \\
\bottomrule
\end{tabular}

\label{tab:revisit_efficiency}

\vspace{-2pt}
\end{table*}

\subsection{Scalable Temporal State Isolation}
\label{sec:partition}

Decoupled memory editing improves the update of an active recurrent state, but it does not resolve the fundamental capacity limitation of fixed-size recurrent memory. As the sequence grows, an increasing amount of historical information must compete within the same fixed-capacity state, leading to accumulated memory interference and degradation of distant information. On the other hand, allowing memory capacity to grow linearly with sequence length approaches the opposite extreme of explicitly retaining the full history, sacrificing the efficiency advantage of recurrent linear attention for long-sequence modeling.

To address this limitation, we allow memory capacity to grow logarithmically with the generation horizon. We follow the standard bounded-horizon setting of controllable video world models, where the requested generation duration is specified before rollout. Given $T$ latent frames after VAE encoding, WorldState maintains $N=\lceil \log_2 T \rceil$ recurrent states. This logarithmic growth provides a natural trade-off between fixed-capacity recurrent memory and explicit memory that grows linearly with history. Compared with a single recurrent state, the total state-storage capacity increases from $O(1)$ to $O(\log T)$, adapting memory capacity to the target generation horizon while providing separately addressable historical states for context-aware routing. Meanwhile, since only a logarithmic number of states need to be accessed at each step, the overall computational complexity remains $O(T\log T)$, avoiding the quadratic cost of modeling the full history.

We partition the $T$ latent frames into $N$ contiguous temporal
buckets $\mathcal{B}_1,\ldots,\mathcal{B}_N$, each containing either
$\lfloor T/N\rfloor$ or $\lceil T/N\rceil$ frames.
Each bucket is assigned to a separate recurrent state. In spatial revisit scenarios, regions observed early in the interaction may become important again after long periods of exploration. We therefore do not assume that the importance of historical information monotonically decreases with temporal distance. Instead, uniform partitioning allocates approximately equal memory capacity to different historical periods, avoiding coarser representations solely because an observation occurred earlier. Comparisons with alternative temporal allocation strategies are provided in the Appendix.
For a frame $t$ in bucket $\mathcal{B}_j$, the live state receives
the new write and the erase correction from completed states:
\begin{equation}
\mathbf S_t^{\mathrm{live}}
=
\mathbf S_{t-1}^{\mathrm{live}}\mathbf M_t
+\mathbf U_t
+\sum_{i<j}\mathbf S_{t-1}^{(i)}(\mathbf M_t-\mathbf D_t).
\label{eq:multi_state_update}
\end{equation}
Each completed state undergoes only channel-wise decay:
\begin{equation}
\mathbf S_t^{(i)}=\mathbf S_{t-1}^{(i)}\mathbf D_t,
\quad i<j.
\label{eq:historical_state_decay}
\end{equation}

The summation term incorporates erase corrections from completed states. Thus, erasure is computed from both the live state and all completed historical states, while the correction and new write are applied only to the live state. Completed states remain subject to channel-wise decay, allowing
their contributions to attenuate over time, but are not directly modified by subsequent erasure or writing operations. Summing the updates of the live and completed states recovers the single-state recurrence with the same update operators. When all historical routing weights are set to one, the two readouts are identical. Temporal isolation makes historical states separately addressable, allowing the context-aware routing mechanism introduced in the following section to selectively weight their contributions to the readout.

\subsection{Context-Aware Memory Routing}
The memory routing module in Fig.~\ref{fig:framework}(a) uses
the current-frame query features to assign context-dependent
read weights to historical temporal buckets. For each attention head, the router takes spatially averaged queries and produces positive weights $r_{t,i}$ for the $N_s$ completed buckets, normalized to unit mean, i.e., $\frac{1}{N_s}\sum_{i=1}^{N_s} r_{t,i}=1$. The weighted historical states are combined with the live state and read using the transformed current-frame queries $\hat{\mathbf Q}_t$, yielding the readout numerator
$\mathbf O_t^{\mathrm{num}}$ before normalization:
\begin{equation}
\mathbf O_t^{\mathrm{num}}
=
\left(
\mathbf S_t^{\mathrm{live}}
+
\sum_{i=1}^{N_s}
r_{t,i}\mathbf S_t^{(i)}
\right)
\hat{\mathbf Q}_t.
\label{eq:routed_readout}
\end{equation}

The live state is always assigned a weight of $1$, while the historical bucket weights are initialized to $1$ so that learning starts from uniform readout. All spatial tokens within the same frame and attention head share the same bucket-level routing weights, but each token still uses its own query to read from the aggregated memory.

The routing mechanism affects only memory readout and does not participate in memory updates. The erase correction is computed from the unweighted sum of the decayed live and completed historical states. This correction and the new write are applied only to the live state, while completed historical states undergo channel-wise decay only. The normalization stream is also excluded from bucket-level routing. This separation allows the model to adaptively retrieve the most relevant historical periods without letting retrieval preferences directly alter how memory is stored or updated.

%% file: sec/3_finalcopy.tex
\section{Experiments}

\subsection{Experimental Setup}

\label{sec:exp_setup}

\textbf{Implementation details.}
WorldState is built upon SANA-WM, a world model with a hybrid attention
architecture. We train the model on RealEstate10K~\citep{realestate10k} and ABot-World~\citep{abot}. The training resolution is
$1280\times704$, and each sample contains 257 RGB frames, corresponding to
33 latent frames after VAE encoding with a temporal downsampling factor of
8. We train on 8 H100 GPUs using the AdamW optimizer with a
learning rate of $1 \times 10^{-4}$ and a global batch size of 8. For results with
refinement, we apply the same independent LTX-2 refiner, consisting of
48 Transformer layers. Further training and inference details are provided
in the Appendix.

\begin{figure*}[!t]
    \centering
    \includegraphics[width=\linewidth]{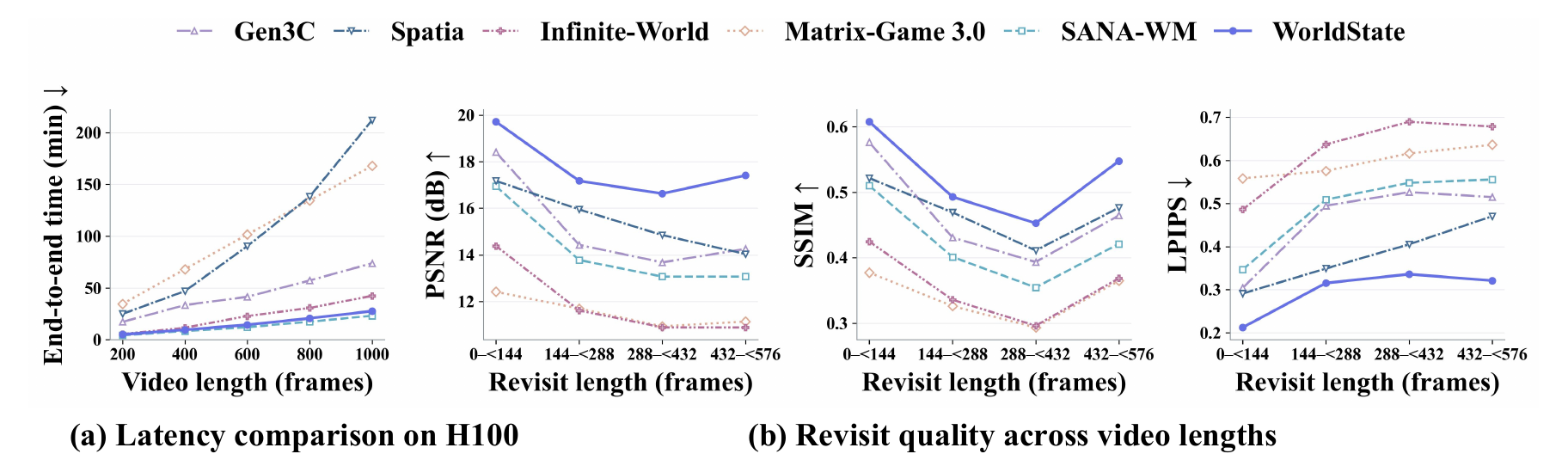}
    \vspace{-12pt}

    \caption{Scaling performance across increasing generation horizons.
(a) End-to-end video generation time under the same resolution.
(b) Long-horizon scene consistency measured between frames generated at
matched revisited viewpoints. }
    \label{fig:length_frame}
    \vspace{-2pt}

\end{figure*}

\textbf{Evaluation.}
We compare our method against Gen3C~\citep{gen3c}, Spatia~\citep{spatia},
Infinite-World~\citep{infinitewm}, Matrix-Game 3.0~\citep{mxg3} and 
SANA-WM~\citep{sanawm}. Our main evaluation is conducted on SANA-Bench~\citep{sanawm}, a long-video TI2V benchmark containing 80 scenes across four categories, with simple and hard camera trajectories. Given a text prompt, an initial frame, and a camera trajectory, each method generates a 961-frame video at 16 FPS under the same protocol. We evaluate spatial memory using revisit pairs and compute PSNR, SSIM, and LPIPS between frames generated at revisited viewpoints. Camera controllability follows SANA-WM, using Pi3 ~\citep{pi3} to estimate poses and reporting RotErr, TransErr, and CamMC. Generation quality is evaluated using eight VBench~\citep{vbench} dimensions, covering subject consistency (SC), background consistency (BC), temporal flickering (TF), motion smoothness (MS), aesthetic quality (AQ), imaging quality (IQ), dynamic degree (DD), and overall consistency (OC), as detailed in Appendix.

We further conduct ground-truth evaluation on RealEstate10K. Following Spatia~\citep{spatia}, we randomly sample 200 videos  from the test split and evaluate from two perspectives. \textbf{Novel View Synthesis} measures PSNR, SSIM, and LPIPS between frames generated along the reference camera trajectory and the corresponding ground-truth frames. \textbf{Closed-Loop} constructs camera trajectories that eventually return to the initial viewpoint and compares the generated return frame with the initial observation using PSNR$_{\mathrm C}$, SSIM$_{\mathrm C}$, and LPIPS$_{\mathrm C}$, evaluating the recovery of previously observed scene content after exploration.

\subsection{Quantitative Results}

\textbf{Long-horizon revisit consistency.} Table~\ref{tab:revisit_efficiency} shows that WorldState substantially improves long-term revisit consistency under both Simple and Hard trajectory settings. Compared with SANA-WM, WorldState increases PSNR from 14.27 to 16.76 on the Simple split and from 14.33 to 16.25 on the Hard split, while also achieving substantially lower LPIPS. These results demonstrate improved long-horizon revisit consistency and support the effectiveness of the proposed memory organization and context-aware routing in recovering historical scene content. Meanwhile, WorldState introduces only moderate inference overhead and remains competitive with existing baselines in terms of inference efficiency and memory consumption.

\textbf{Camera controllability and generation quality.}
WorldState also demonstrates strong camera controllability and generation quality in Table~\ref{tab:pose_vbench}. On
the Simple-Trajectory split, compared with SANA-WM, WorldState reduces RotErr,
TransErr, and CamMC from $5.17$, $1.55$, and $1.57$ to $3.16$, $1.25$, and
$1.26$, respectively, demonstrating more accurate trajectory following.
Meanwhile, WorldState achieves competitive VBench Overall performance and
outperforms Matrix-Game 3.0 and the other unrefined baselines, particularly in subject and background consistency, while remaining competitive in visual quality. Using the same long-video refiner as SANA-WM further improves the visual quality of WorldState. The refiner serves primarily as a visual enhancement module and does not participate in long-term memory modeling. These results demonstrate that WorldState strengthens long-term memory without compromising camera controllability or generation
quality.
\begin{table*}[!t]
\centering
\small
\setlength{\tabcolsep}{3.8pt}
\renewcommand{\arraystretch}{1.08}

\setlength{\heavyrulewidth}{1.2pt}
\setlength{\lightrulewidth}{0.5pt}
\setlength{\cmidrulewidth}{0.5pt}
\caption{
Camera pose accuracy and VBench results on the 1-min benchmark.
}
\resizebox{\textwidth}{!}{
\begin{tabular}{l|ccc|ccccccccc}
\toprule
\multirow{2}{*}{\textbf{Method}}

& \multicolumn{3}{c|}{\textbf{Camera Pose $\downarrow$}}
& \multicolumn{9}{c}{\textbf{VBench $\uparrow$}} \\
\cmidrule(lr){2-4}
\cmidrule(l){5-13}
&R & T & CMC &
SC & BC & TF & MS & AQ & IQ & DD & OC & Overall \\
\midrule

\multicolumn{13}{l}{\textit{Simple-Trajectory Split}} \\

Gen3C
&14.51 & 1.92 & 1.99
& 0.8150 &0.8811 &0.9678 & 0.9912
&0.5076  &0.5982  & 0.7375 &0.2298  & 0.7674\\

Spatia
&5.85 &1.63  & 1.65
& 0.8803 & 0.9150& 0.9628& 0.9787
&  0.5629& 0.7005 & 0.4500 & 0.2465 &0.7797 \\

Infinite-World
&16.47 &2.23  & 2.41
&0.8369  & 0.8568 & 0.9578& 0.9856
&0.5256  & 0.6927 & 0.8875 & 0.2487 &0.7882 \\

Matrix-Game 3.0
& 11.72& 1.76 & 1.84
&0.7918  & 0.8788&0.9347 & 0.9760
& 0.4257 & 0.7173 & 0.9750 & 0.2038 &0.7650 \\

SANA-WM
& 5.17 & 1.55 & 1.57
&0.8746  & 0.9177&  0.9524
&0.9780  & 0.5557 &0.6938  & 0.6375 & 0.2479 &0.7869\\

SANA-WM + refiner
&\cellcolor{rankthree} 5.15& \cellcolor{rankthree}1.40  & \cellcolor{rankthree}1.42
 &0.8875 &0.9308 & 0.9633
& 0.9862 &0.5866  &0.7226  & 0.6125 &0.2485 &\cellcolor{ranktwo}0.8080 \\

WorldState 
& \cellcolor{rankone}3.16 & \cellcolor{rankone} 1.25 &\cellcolor{rankone} 1.26
& 0.8856 &0.9244 & 0.9579 & 0.9816
&0.5572  & 0.6966 & 0.6375 & 0.2422 & \cellcolor{rankthree}0.7951\\

WorldState + refiner
& \cellcolor{ranktwo}4.21 & \cellcolor{ranktwo}1.38  & \cellcolor{ranktwo}1.39
& 0.8926 & 0.9350 &0.9666 & 0.9881
&0.5871  & 0.7232 & 0.6125 & 0.2481 & \cellcolor{rankone}0.8124 \\

\midrule

\multicolumn{13}{l}{\textit{Hard-Trajectory Split}} \\

Gen3C
&19.97 &1.83  & 1.97
& 0.7985 &0.8740 & 0.9591& 0.9902
& 0.4971 & 0.6002 & 0.9750 & 0.2337 &0.7759 \\

Spatia
& 16.34& 1.71 & 1.83
&  0.8654&0.9080 & 0.9572
& 0.9773 & 0.5489 & 0.6903 & 0.7625 & 0.2458&0.7929\\

Infinite-World
&20.29 & 1.77 & 1.93
&0.8329 & 0.8823& 0.9570
& 0.9750 & 0.5401 &0.6713  &0.9500 &0.2477 & 0.7904 \\

Matrix-Game 3.0
&21.83 & 1.77 & 1.94
&0.7998  &0.8799 &0.9368 & 0.9762
& 0.4276 & 0.7136 & 0.9875 &0.2102  &0.7684 \\

SANA-WM
& \cellcolor{rankthree}7.61&  1.51& 1.56
& 0.8591 & 0.9076&0.9457 & 0.9757
& 0.5356 &  0.6891& 0.9250 &0.2484& 0.7963 \\

SANA-WM + refiner
& 8.31& \cellcolor{rankthree}1.39 &\cellcolor{rankthree} 1.44
& 0.8712 & 0.9214 &0.9573 & 0.9847
& 0.5670 & 0.7145 & 0.8875 & 0.2473 & \cellcolor{ranktwo}0.8167 \\

WorldState 
&\cellcolor{rankone} 3.99& \cellcolor{rankone}1.06  &\cellcolor{rankone} 1.08
& 0.8709 & 0.9117& 0.9515& 0.9799
& 0.5393 & 0.6913 & 0.8500 & 0.2453 & \cellcolor{rankthree}0.7990\\

WorldState + refiner
&\cellcolor{ranktwo} 5.12&\cellcolor{ranktwo} 1.12 &\cellcolor{ranktwo} 1.15
& 0.8805 & 0.9242&0.9601 & 0.9868
& 0.5714 &  0.7157& 0.8250 &  0.2480&  \cellcolor{rankone}0.8173\\

\bottomrule
\end{tabular}
}

\label{tab:pose_vbench}

\vspace{-2pt}
\end{table*}

\begin{table}
     \centering
\small
\setlength{\tabcolsep}{2pt}
\renewcommand{\arraystretch}{1.0}

\setlength{\heavyrulewidth}{1.2pt}
\setlength{\lightrulewidth}{0.5pt}
\setlength{\cmidrulewidth}{0.5pt}
{\fontsize{7.5pt}{8.2pt}\selectfont
\caption{
Quantitative comparison on RealEstate10K. All metrics are computed against ground truth for novel-view synthesis and closed-loop evaluation, while PSNR$_{\mathrm{C}}$, SSIM$_{\mathrm{C}}$, and LPIPS$_{\mathrm{C}}$ measure closed-loop spatial consistency between the initial and final revisited frames.
}
\label{tab:memory_comparison}

\begin{tabular}{lccc|ccc}
\toprule
\multirow{2}{*}{\textbf{Method}}
& \multicolumn{3}{c|}{\textbf{Novel View Synthesis}}
& \multicolumn{3}{c}{\textbf{Closed-Loop}} \\
\cmidrule(lr){2-4}
\cmidrule(l){5-7}

& PSNR$\uparrow$
& SSIM$\uparrow$
& LPIPS$\downarrow$
& PSNR$_{\mathrm C}$$\uparrow$
& SSIM$_{\mathrm C}$$\uparrow$
& LPIPS$_{\mathrm C}$$\downarrow$ \\
\midrule

Gen3C
& 16.217 & 0.495 & 0.409
& 16.340 & 0.489 & 0.416 \\
Spatia
& 16.381 & 0.486& 0.329
& 16.330 & 0.481 & 0.348  \\
Infinite-World
& 12.833 & 0.371 & 0.515
& 11.800  & 0.350 & 0.637  \\
Matrix-Game 3.0
& 11.935  & 0.346 & 0.573 
& 10.799 & 0.315 & 0.646  \\
SANA-WM
& 15.186 & 0.446 & 0.437
& 13.240 & 0.386 & 0.545  \\
WorldState
&\textbf{18.305}  & \textbf{0.542} & \textbf{0.269} 
& \textbf{16.404} & \textbf{0.509} &\textbf{ 0.347}  \\

\bottomrule
\end{tabular}
}

\vspace{-12pt}
\end{table}

\textbf{Ground-truth evaluation.}
As shown in Table~\ref{tab:memory_comparison}, WorldState achieves competitive performance on novel-view synthesis and closed-loop revisit evaluation on RealEstate10K. For novel-view synthesis, higher PSNR and SSIM together with lower LPIPS indicate that WorldState generates scene content more consistent with the corresponding ground-truth observations along the reference trajectory. For closed-loop evaluation, WorldState more accurately recovers the scene at the initial viewpoint after long-horizon camera motion, further demonstrating its ability to preserve and reuse distant spatial information during generation.

\textbf{Scaling Analysis.} Figure~\ref{fig:length_frame}(a) compares the end-to-end generation time at different video lengths on a single H100 GPU under the same settings. WorldState maintains favorable inference efficiency as the generation horizon increases. Fig~\ref{fig:length_frame}(b) further reports long-term memory performance under different revisit distances. Specifically, we select historical videos of varying lengths from RealEstate10K and provide the corresponding observations and camera trajectories to revisit previously observed regions. Although revisit performance gradually degrades for all methods as the revisit distance increases, WorldState consistently maintains stronger and more stable performance, indicating its ability to better preserve and recover early scene information over extended horizons.
\vspace{1pt}
\subsection{Qualitative Results}

\begin{figure*}[!t]
    \centering
    \includegraphics[width=\linewidth]{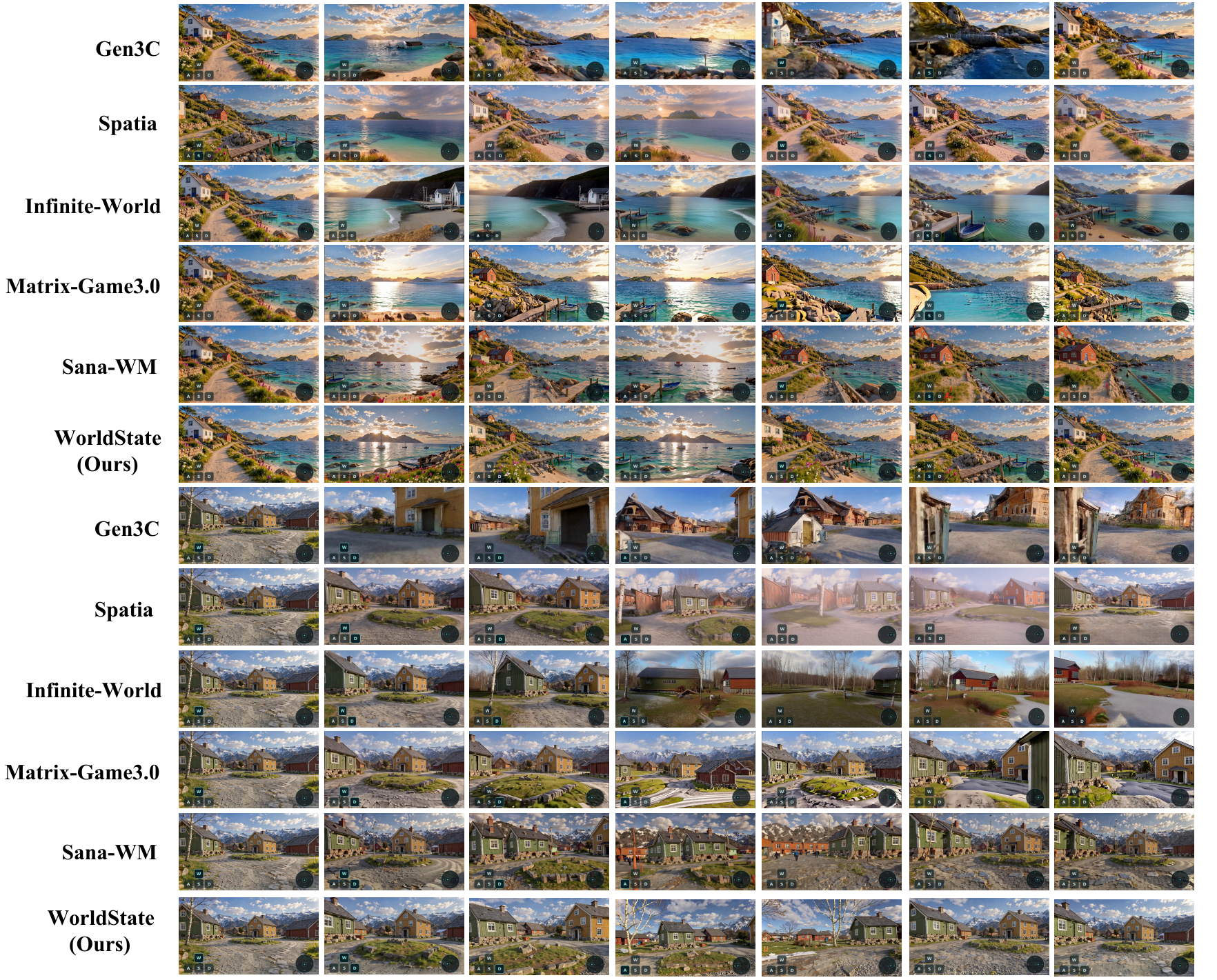}
    \vspace{-22pt}
    \caption{One-minute visual comparison with five representative baselines.
WorldState maintains scene structure and appearance across long temporal gaps
and out-of-view intervals.}
    \label{fig:3}
    \vspace{-12pt}

\end{figure*}

We present a visual comparison with representative world models in  Fig.~\ref{fig:3} under one-minute long-horizon interaction and spatial revisit scenarios. Gen3C and Spatia rely on explicit geometric or spatial memories, but remain susceptible to errors in geometry estimation and historical reprojection during long rollouts. Infinite-World supports long-horizon generation through compressed historical representations, yet details from distant historical scenes may gradually deteriorate as generation proceeds. Matrix-Game 3.0 and SANA-WM generate coherent dynamics and respond to camera motion, but exhibit noticeable drift when revisiting previously observed regions.
In contrast, WorldState preserves historical scene information through scalable, temporally partitioned recurrent states and selectively accesses relevant states through query-conditioned routing. It maintains global landmarks after hundreds of frames and preserves scene consistency during long-range loop closures where baseline methods exhibit noticeable drift, illustrating the effectiveness of scalable implicit memory in mitigating long-term memory overwriting and interference. Additional qualitative results and full-length videos are provided in Appendix and the supplementary material, respectively.

\subsection{Ablation Studies}
We conduct controlled ablations to evaluate each WorldState component and different temporal memory allocation strategies. All variants and our base model are trained using the same training setup for a fair comparison.

\textbf{Effectiveness of long-term memory design.}
Table~\ref{tab:ablation_a} summarizes the component ablation of WorldState. Temporal partitioning provides separately addressable historical states for context-aware retrieval and allows memory capacity to scale with the specified generation horizon. To assess the inference-time contribution of nonuniform routing, we use the same trained model and compare learned routing weights with all historical routing weights set to one. Compared with the E+I configuration, enabling learned routing increases PSNR from 16.06 to 16.17. The complete model achieves the best overall performance, improving PSNR by 1.28 dB over the single-state baseline. These results demonstrate the complementary roles of decoupled memory editing, scalable historical-state organization, and context-aware retrieval, which helps reduce cross-period interference in video models based on linear attention and enables selective access to relevant historical information during spatial revisits.

\begin{table}[t]
\centering
\fontsize{8pt}{9pt}\selectfont
\renewcommand{\arraystretch}{1.15}
\setlength{\tabcolsep}{4pt}

\caption{
Component ablation of WorldState.
The last two rows share the same checkpoint.
In the third row, routing is disabled only at inference
by setting all historical routing weights to one.
}
\label{tab:ablation_a}

\begin{tabular}{@{}ccc|ccc@{}}
\toprule
\shortstack{ \textbf{Editing}}
& \shortstack{\textbf{Isolation}}
& \shortstack{\textbf{Routing}}
& \textbf{PSNR}$\uparrow$
& \textbf{SSIM}$\uparrow$
& \textbf{LPIPS}$\downarrow$
 \\
\midrule

& & &
14.89 & 0.3647 & 0.3869  \\

\checkmark & & &
15.31 & 0.3706 & 0.3939 \\

\checkmark & \checkmark & &
16.06 & 0.4024 & 0.3823  \\

\checkmark & \checkmark & \checkmark &
\textbf{16.17} &
\textbf{0.4108} &
\textbf{0.3790} \\

\bottomrule
\end{tabular}
\vspace{-12pt}
\end{table}

\textbf{Memory capacity and historical-state updates.}
Table~\ref{tab:state_ablation_b} shows that enlarging the single recurrent state improves revisit consistency, while WorldState performs better under a comparable state storage budget. WorldState combines temporal isolation with context-aware routing to selectively read historical states. More importantly, a monolithic state has a fixed size and cannot allocate capacity on demand for different generation horizons, preventing adaptive growth. 
\begin{table}[!h]
\centering
\fontsize{8.8pt}{9.6pt}\selectfont
\renewcommand{\arraystretch}{1.08}
\setlength{\tabcolsep}{3pt}

\caption{
Ablation of memory-state design and historical-state
update strategies.
\#Sn denotes the number of recurrent states.
For multi-state variants, Decay, Erase, and Write indicate
the operations applied to completed historical states;
for single-state variants, they refer to the single recurrent state.
}
\label{tab:state_ablation_b}

\resizebox{\columnwidth}{!}{%
\begin{tabular}{@{}lcccc|ccc@{}}
\toprule
\textbf{Setting}
& \textbf{\#Sn}
& \textbf{Decay}
& \textbf{Erase}
& \textbf{Write}
& \textbf{PSNR}$\uparrow$
& \textbf{SSIM}$\uparrow$
& \textbf{LPIPS}$\downarrow$ \\
\midrule

Single-State
& $1$ & \checkmark & \checkmark & \checkmark
& 14.89 & 0.3647 & 0.3869  \\

Capacity-Matched
& $1$ & \checkmark & \checkmark & \checkmark
& 16.05 & 0.3814 & 0.3793 \\

True Sealing
& $N$ & $\times$ & $\times$ & $\times$
& 14.83 & 0.3567 & 0.4783  \\

Historical Erasure
& $N$ & \checkmark & \checkmark & $\times$
& 16.13 & \textbf{0.4178} & 0.3842  \\

\textbf{Decay-Only}
& $N$ & \checkmark & $\times$ & $\times$
& \textbf{16.17} & 0.4108 & \textbf{0.3790} \\

\bottomrule
\end{tabular}%
}
\end{table}
Completely sealing historical states prevents early memories from being overwritten, but also permanently preserves redundant and outdated associations at their original scale. As more historical states accumulate, these stale components persist in the aggregated readout. Channel-wise decay instead gradually suppresses unreliable components without introducing new content. In contrast, directly applying key-conditioned erasure to completed states allows future frames to repeatedly modify stored memories, thereby undermining temporal isolation. WorldState therefore retains only channel-wise decay for completed states, achieving the best overall balance between limiting stale-information accumulation and preventing continual
modification of historical content.

%% file: sec/conclusion.tex
\section{Conclusion}
 We propose WorldState, a scalable implicit memory architecture for interactive video world models, designed to mitigate memory interference and forgetting arising from continually writing new observations into a shared, fixed-capacity recurrent state. WorldState enables stable preservation and accurate recovery of long-term memories by decoupling memory erasure from writing, isolating historical states from different temporal periods, and selectively retrieving relevant information based on the current context. Experimental results demonstrate that, while maintaining efficient generation, WorldState substantially improves long-term  spatial revisit consistency and visual quality, providing an effective approach toward interactive world models with persistent memory.

%% file: sec/X_suppl.tex
\clearpage
\maketitlesupplementary

\section{Training Data and Implementation Details}
\label{app:implementation}

\subsection{Datasets and Preprocessing}
\label{app:data}

\textbf{Data sources and preprocessing.}
We construct a camera-trajectory-conditioned training set from ABot-World and RealEstate10K, containing approximately 22,000 and 10,000 video clips, respectively. All training samples are standardized to 16 FPS while preserving temporal alignment between video frames and their corresponding camera parameters. After trajectory augmentation, each training clip contains 257 RGB frames, which are encoded using the same VAE as the generation model. With a temporal downsampling factor of 8, each clip is represented by 33 latent frames. Measured by the duration of the augmented training clips, the resulting dataset contains approximately 150 hours of video. Note that this duration is computed over the actual training sequences and therefore includes repeated observations introduced by trajectory revisits, rather than the duration of deduplicated source footage.

\textbf{Visualization samples.}
The initial frames shown in our qualitative results are sourced from SANA-Bench and RealEstate10K, or generated using GPT Image 2. For these samples, we use Qwen3-VL~\citep{qwen3vl} to generate image descriptions,
which are used as text conditions for video generation.

\subsection{Revisit-Trajectory Construction}
\label{app:trajectory_construction}

To provide explicit supervision for revisiting previously observed viewpoints, we synchronously reorder video frames and their corresponding camera poses to construct two types of augmented trajectories: full revisits and asymmetric partial revisits. For a full revisit, we concatenate a forward sequence with its reversed sequence while avoiding duplication of the turning frame, such that the trajectory eventually returns to the initial viewpoint. For example, a 129-frame source clip yields a $129+128=257$-frame full-revisit sequence. For an asymmetric partial revisit, a shorter reversed segment is appended to the forward sequence, with the return segment accounting for 15\%--45\% of the final sequence and terminating before reaching the initial viewpoint. This produces training samples with diverse turning points and revisit intervals.

\subsection{Backbone Architecture}
\label{app:backbone}

WorldState is built upon the official SANA-WM model~\citep{sanawm}. Its
backbone is a chunk-causal Diffusion Transformer consisting of 20
Transformer blocks, including 15 frame-wise Gated DeltaNet (GDN) linear
attention blocks and 5 full-attention blocks. A full-attention block is
inserted after every three consecutive linear-attention blocks.

We replace all GDN layers in the backbone with the proposed linear-attention
module that supports fine-grained memory editing. The model has a hidden
dimension of 2,240. Each linear-attention layer contains 20 attention heads,
with a head dimension of 112.

When introducing WorldState, we retain the pretrained query, key, value,
and output projections of the original GDN layers. We augment each recurrent
attention module with independent erase, write, and channel-wise decay
projections, together with routing parameters for reading from different
temporal states.

\subsection{Memory Tensors and Gate Parameterization}
\label{app:memory_parameterization}

To avoid confusion with the diffusion time step, we use $t$ to denote the
latent video-frame index and $\tau$ to denote the diffusion denoising time
step.

In our implementation, the query, key, and value tensors are stored in
token-first format:
\begin{equation}
\widetilde{\mathbf Q},
\widetilde{\mathbf K},
\widetilde{\mathbf V}
\in
\mathbb R^{B\times H\times F\times S\times D},
\end{equation}
where $B$ denotes the batch size, $H=20$ is the number of attention heads,
$F$ is the number of latent video frames in the current attention forward
pass, $S$ is the number of spatial tokens per frame, and $D=112$ is the
dimension of each attention head.

For consistency with the matrix notation used in the main text, we transpose
the token and channel dimensions for each sample, attention head, and frame:
\begin{equation}
\mathbf Q_t=\widetilde{\mathbf Q}_t^\top,\qquad
\mathbf K_t=\widetilde{\mathbf K}_t^\top,\qquad
\mathbf V_t=\widetilde{\mathbf V}_t^\top,
\end{equation}
such that
\begin{equation}
\mathbf Q_t,\mathbf K_t,\mathbf V_t
\in
\mathbb R^{D\times S}.
\end{equation}
Accordingly, the recurrent memory state of each sample and attention head is
represented as
\begin{equation}
\mathbf S_t\in\mathbb R^{D\times D}.
\end{equation}
The memory readout in the main-text notation has shape $D\times S$ and is
transposed back to the token-first format before the output projection.

For an input resolution of $1280\times704$, spatial compression and patch
embedding produce a latent spatial grid of size $40\times22$, resulting in
$S=880$ spatial tokens per frame. Note that $S$ varies with the input
resolution and is not a fixed model constant.

The backbone feature computation is performed in BF16. The memory matrices,
normalization states, and the main matrix operations involved in the
recurrent update are accumulated in FP32 to improve numerical stability over
long sequences.

The original per-token update-gate vector is defined as
\begin{equation}
\mathbf b_t
=
\sigma\left(
\mathbf b_t^{\mathrm{logit}}
\right)
\in\mathbb R^S.
\end{equation}
In the main-text equations,
\begin{equation}
\boldsymbol{\beta}_t
=
\operatorname{Diag}(\mathbf b_t)
\in\mathbb R^{S\times S}
\end{equation}
denotes the corresponding diagonal gate matrix. This convention makes
$\mathbf K_t\boldsymbol{\beta}_t\mathbf K_t^\top$ and
$\mathbf V_t\boldsymbol{\beta}_t\mathbf K_t^\top$ both
$D\times D$ matrices.

WorldState introduces independent erase and write residuals on top of the
original gate logits. Let $\mathbf X_t$ denote the current-frame features in
token-first format. The gates used in the main-text matrix notation are
defined as
\begin{equation}
\mathbf e_t
=
\left[
\sigma\left(
\mathbf b_t^{\mathrm{logit}}\mathbf 1_D^\top
+
f_{\mathrm{erase}}(\mathbf X_t)
\right)
\right]^\top,
\end{equation}
\begin{equation}
\mathbf w_t
=
\left[
\sigma\left(
\mathbf b_t^{\mathrm{logit}}\mathbf 1_D^\top
+
f_{\mathrm{write}}(\mathbf X_t)
\right)
\right]^\top,
\end{equation}
where
\begin{equation}
\mathbf e_t,\mathbf w_t\in\mathbb R^{D\times S}.
\end{equation}
Here, $\mathbf 1_D\in\mathbb R^D$ broadcasts the original per-token gate
logits across the channel dimension, while $f_{\mathrm{erase}}$ and
$f_{\mathrm{write}}$ are zero-initialized linear projections with outputs in
$\mathbb R^{S\times D}$. The erase gate controls the removal of historical
associations along the key dimension, whereas the write gate controls the
incorporation of new content along the value dimension.

The channel-wise decay vector is predicted from the spatially averaged
features of the current frame:
\begin{equation}
\boldsymbol{\gamma}_t\in(0,1]^D.
\end{equation}
Its corresponding diagonal matrix
$\operatorname{Diag}(\boldsymbol{\gamma}_t)\in\mathbb R^{D\times D}$
allows different memory channels to learn distinct retention rates. The
implementation does not impose an explicit strictly positive lower bound on
$\gamma_{t,d}$. Consequently, extremely small decay values may underflow to
zero under finite-precision computation.

Queries and keys are first processed by the RMS normalization inherited from
SANA-WM and are subsequently mapped to nonnegative features through ReLU.
The scaling factor
\begin{equation}
c=(DS)^{-1/2}
\end{equation}
is applied only to the post-ReLU keys and is not applied to the queries or
values. The queries and keys in the main numerator stream are further
processed with rotary positional embeddings, whereas the denominator stream
uses the unrotated nonnegative queries and keys.

\subsection{Training Configuration}
\label{app:training}

WorldState is trained using a two-stage strategy. In the first stage, we
train the full model for 6,000 iterations, enabling it to learn fine-grained
recurrent memory editing through independent erase, write, and channel-wise
decay operations.

In the second stage, we continue training for another 6,000 iterations
after introducing temporal state partitioning and context-aware routing.
This stage enables the model to organize different historical periods into
temporally isolated recurrent states and selectively retrieve relevant
historical information according to the current generation context.

\paragraph{Router Parameterization.}
For each attention head, the router computes index-based
routing scores by matching spatially averaged current-frame
queries with learnable keys and biases associated with
temporal bucket indices. To further capture the relevance
of historical states, the router incorporates historical
memory content, relative camera poses, and temporal distances
through a scoring function shared across historical buckets.
The resulting routing scores for completed historical buckets
undergo smooth bounding and exponentiation, followed by
normalization to unit mean.

\subsection{Inference Configuration}
\label{app:inference}
WorldState generates videos at a resolution of $1280\times704$ and 16 FPS. During evaluation, each camera trajectory contains 961 RGB frames, corresponding to 121 latent frames after temporal VAE encoding. Stage-1 generation uses the chunk-flow Euler sampler with 60 denoising steps, a classifier-free guidance (CFG) scale of 5, and a flow shift of 8.

\section{Evaluation Protocols}
\label{app:sana_bench}

\paragraph{Benchmark overview.}
SANA-Bench~\citep{sanawm} evaluates one-minute video generation conditioned on an initial image and a camera trajectory. Each test sample contains an initial scene image, a text prompt, and per-frame camera intrinsics and extrinsics. The benchmark consists of 80 scenes evenly distributed across four categories: game-style scenes, indoor scenes, urban outdoor scenes, and natural outdoor scenes. Each category contains 20 scenes. The same scenes are evaluated using both the Simple and Hard trajectory splits, resulting in 160 generated videos per model. Each trajectory contains 961 frames at 16 FPS, corresponding to approximately 60 seconds of video.

The Simple split covers slow curved motion with return, S-shaped motion, orbiting observation, backward motion with return, forward exploration with panning and revisiting, lateral orbiting, L-shaped motion with return, figure-eight motion, approach-and-retreat motion, and indoor exploration. The Hard split contains large-scale orbiting, stepwise ascent, long-range out-and-back motion, crossing zigzag motion, forward motion with large panning, double-loop motion, elevation changes with downward viewing, spiral descent, corner peeking, and vertical motion combined with horizontal panning. Since SANA-Bench does not provide ground-truth future videos, it primarily evaluates camera controllability, generation quality, and self-consistency during spatial revisits. For the ablation studies in the main text, we evaluate spatial revisit consistency on subsets of SANA-Bench and RealEstate10K, using constructed revisit trajectories
for the latter. Since VBench includes text-consistency
evaluation and the constructed RealEstate10K sequences
contain ground-truth historical frames and vary in length,
we report only PSNR, SSIM, and LPIPS to maintain a
consistent evaluation protocol across both datasets.
All ablation variants are evaluated under the same
settings to ensure a fair comparison.

\paragraph{Spatial revisit consistency.}
Revisit consistency is evaluated using pairs of frames from the same generated video that have similar camera viewpoints but occur at different times. Candidate frame pairs are provided by the trajectory metadata and ranked according to their camera-viewpoint matching scores. We compute PSNR, SSIM, and LPIPS between the selected frame pairs to evaluate whether a model preserves consistent scene structure and visual appearance when returning to a previously observed region.

\paragraph{Camera controllability.}
Following the official protocol, we first use Pi3~\citep{pi3} to estimate the camera trajectory from each generated video. The estimated trajectory is then aligned with the target input trajectory, and RotErr, TransErr, and CamMC are reported. The video is sampled every four frames, yielding at most 241 camera viewpoints for a 961-frame video. RotErr measures the average angular error between the aligned camera orientations, TransErr measures the average aligned positional error, and CamMC jointly measures the discrepancy between the estimated and target camera rotations and translations.

\paragraph{Video quality and Overall score.}
We compute the Overall score from seven VBench quality dimensions: subject consistency (SC), background consistency (BC), temporal flickering (TF), motion smoothness (MS), aesthetic quality (AQ), imaging quality (IQ), and dynamic degree (DD). The raw score $s_d$ of each dimension $d$ is normalized using the official fixed lower and upper bounds:
\begin{equation}
\hat{s}_d =
\operatorname{clip}
\left(
\frac{s_d-m_d^{\min}}
     {m_d^{\max}-m_d^{\min}},
0,1
\right).
\label{eq:vbench_normalization}
\end{equation}

The normalization ranges and weights are summarized in
Table~\ref{tab:vbench_normalization}.

\begin{table}[t]
\centering
\small
\setlength{\tabcolsep}{7pt}
\renewcommand{\arraystretch}{1.05}
\begin{tabular}{lccc}
\toprule
\textbf{Dimension}
& $\boldsymbol{m_d^{\min}}$
& $\boldsymbol{m_d^{\max}}$
& \textbf{Weight} \\
\midrule
SC & 0.1462 & 1.0000 & 1.0 \\
BC & 0.2615 & 1.0000 & 1.0 \\
TF & 0.6293 & 1.0000 & 1.0 \\
MS & 0.7060 & 0.9975 & 1.0 \\
AQ & 0.0000 & 1.0000 & 1.0 \\
IQ & 0.0000 & 1.0000 & 1.0 \\
DD & 0.0000 & 1.0000 & 0.5 \\
\bottomrule
\end{tabular}
\caption{Official normalization ranges and weights used to compute the VBench Overall score on SANA-Bench.}
\label{tab:vbench_normalization}
\end{table}

The final Overall score is computed as
\begin{equation}
\mathrm{Overall}
=
\frac{
\hat{s}_{\mathrm{SC}}
+\hat{s}_{\mathrm{BC}}
+\hat{s}_{\mathrm{TF}}
+\hat{s}_{\mathrm{MS}}
+\hat{s}_{\mathrm{AQ}}
+\hat{s}_{\mathrm{IQ}}
+0.5\hat{s}_{\mathrm{DD}}
}{6.5}.
\label{eq:vbench_overall}
\end{equation}
We report this score on a $0$--$1$ scale. Overall consistency (OC), spatial-revisit metrics, camera errors, and long-horizon quality-degradation metrics are reported separately and are not included in the Overall score.
\section{Additional Quantitative Analysis}
\label{app:additional_quantitative}

\begin{table*}[h!]
\centering
\small
\setlength{\tabcolsep}{6pt}
\renewcommand{\arraystretch}{1.08}

\begin{tabular}{lccc|ccc}
\toprule
\multirow{2}{*}{\textbf{Method}}
& \multicolumn{3}{c|}{\textbf{Simple-Trajectory}}
& \multicolumn{3}{c}{\textbf{Hard-Trajectory}} \\
\cmidrule(lr){2-4}
\cmidrule(l){5-7}

& $\mathrm{IQ}_{0\text{--}10}\uparrow$
& $\mathrm{IQ}_{50\text{--}60}\uparrow$
& $\Delta \mathrm{IQ}\downarrow$
& $\mathrm{IQ}_{0\text{--}10}\uparrow$
& $\mathrm{IQ}_{50\text{--}60}\uparrow$
& $\Delta \mathrm{IQ}\downarrow$ \\
\midrule

Spatia
& 0.7436 & 0.6813 & 0.0623
& 0.7387 & 0.6889 & 0.0498 \\

SANA-WM
& 0.7264 & 0.6803 & 0.0461
& 0.7308 & 0.6912 & 0.0396 \\

WorldState
& 0.7213 & 0.6836 & 0.0377
& 0.7251 & 0.6923 & 0.0328 \\

\bottomrule
\end{tabular}

\caption{
Long-horizon visual quality degradation on the 1-min benchmark.
$\mathrm{IQ}_{0\text{--}10}$ and $\mathrm{IQ}_{50\text{--}60}$ denote the
VBench imaging quality scores over the first and last 10-second segments,
respectively. We define
$\Delta \mathrm{IQ}
=
\mathrm{IQ}_{0\text{--}10}
-
\mathrm{IQ}_{50\text{--}60}$,
where a smaller value indicates less visual quality degradation over time.
}
\label{tab:temporal_iq_degradation}
\end{table*}

\textbf{Long-Horizon Visual Quality.}
As shown in Table~\ref{tab:temporal_iq_degradation}, WorldState exhibits the smallest decrease in visual quality from the first to the last 10-second segment on both the Simple and Hard trajectory splits. Although its initial imaging quality is not the highest, it achieves the highest IQ score in the final segment, demonstrating more stable visual quality over
long generation horizons.

\textbf{Memory Scaling Strategy.}
Table~\ref{tab:state_growth_strategy} shows that both adaptive scaling strategies substantially outperform the fixed single-state baseline. Square-root scaling achieves slightly higher PSNR and SSIM but requires more states and longer generation time. In contrast, logarithmic scaling
achieves comparable revisit performance with fewer states and faster generation, while obtaining better LPIPS, providing a more favorable trade-off between generation quality and efficiency.

\begin{table*}[t]
\centering
\small
\setlength{\tabcolsep}{3.0pt}
\renewcommand{\arraystretch}{1.08}

\begin{tabular}{lcc|cccc}
\toprule
\textbf{Growth Strategy}
& \textbf{\# States}
& \textbf{Total State Compute}
& \textbf{Gen. Time(s)}$\downarrow$
& \textbf{PSNR}$\uparrow$
& \textbf{SSIM}$\uparrow$
& \textbf{LPIPS}$\downarrow$ \\
\midrule

Fixed
& $1$
& $O(T)$
&1302.6 & 14.66 & 0.3835 & 0.3928  \\

Square Root
& $\lceil\sqrt{T}\rceil$
& $O(T^{3/2})$
& 1531.1 & 16.36 & 0.4256 & 0.3777\\

Logarithmic
& $\lceil\log_2 T\rceil$
& $O(T\log T)$
& 1462.6 &16.28  & 0.4170 &0.3756   \\
\bottomrule
\end{tabular}
\caption{
Comparison of different memory-state growth strategies at the longest
evaluation horizon. Fixed maintains a single recurrent state regardless of the generation horizon, while Square Root and Logarithmic increase the number of states as $\lceil\sqrt{T}\rceil$ and $\lceil\log_2 T\rceil$, respectively. All variants use the same per-state dimension.
}
\label{tab:state_growth_strategy}
\end{table*}

\begin{table*}[t]
\centering
\fontsize{9pt}{9.6pt}\selectfont

\setlength{\tabcolsep}{2pt}
\renewcommand{\arraystretch}{1.08}
\begin{tabular}{lccccc}
\toprule
\textbf{Allocation Strategy}
& \textbf{Temporal Spans}
& \textbf{PSNR}$\uparrow$
& \textbf{SSIM}$\uparrow$ 
& \textbf{LPIPS}$\downarrow$ 

& \textbf{VBench}$\uparrow$ 

\\
\midrule
Fine-to-Coarse
& $1,2,4,8,\ldots$
& 15.33 & 0.3588&0.4174 &0.7720\\

Coarse-to-Fine
& $\ldots,8,4,2,1$
& 15.22 & 0.3835&0.4128 & 0.7659 \\

\textbf{Uniform}
& Approximately Equal
&16.28  & 0.4170 &0.3756  &0.7852 \\
\bottomrule
\end{tabular}
\caption{Ablation on temporal memory allocation strategies.}
\label{tab:memory_allocation}
\end{table*}
\textbf{Temporal Memory Allocation.} We further investigate how historical observations should be distributed across multiple memory states in Tab.~\ref{tab:memory_allocation}. Under the same number of memory states and the same overall memory budget, we compare three temporal allocation strategies: Fine-to-Coarse, Coarse-to-Fine, and Uniform allocation.

Fine-to-Coarse allocation preserves earlier history at finer temporal granularity while progressively increasing the temporal span covered by later memory states. Coarse-to-Fine follows the opposite design, allocating finer memory capacity to recent observations while compressing distant history more aggressively. In contrast, our Uniform allocation distributes memory capacity approximately evenly across the entire interaction history. This design is motivated by the fact that the importance of historical observations in spatial revisits does not necessarily decay with temporal distance: a region observed early in the interaction may become critical again after a long trajectory. This experiment therefore evaluates whether balanced temporal allocation is more suitable for long-term spatial revisits than memory organizations biased toward either early or recent history.

\section{Additional Qualitative Results}
\label{app:additional_qualitative}

\begin{figure*}
    \centering
    \includegraphics[width=0.9\linewidth]{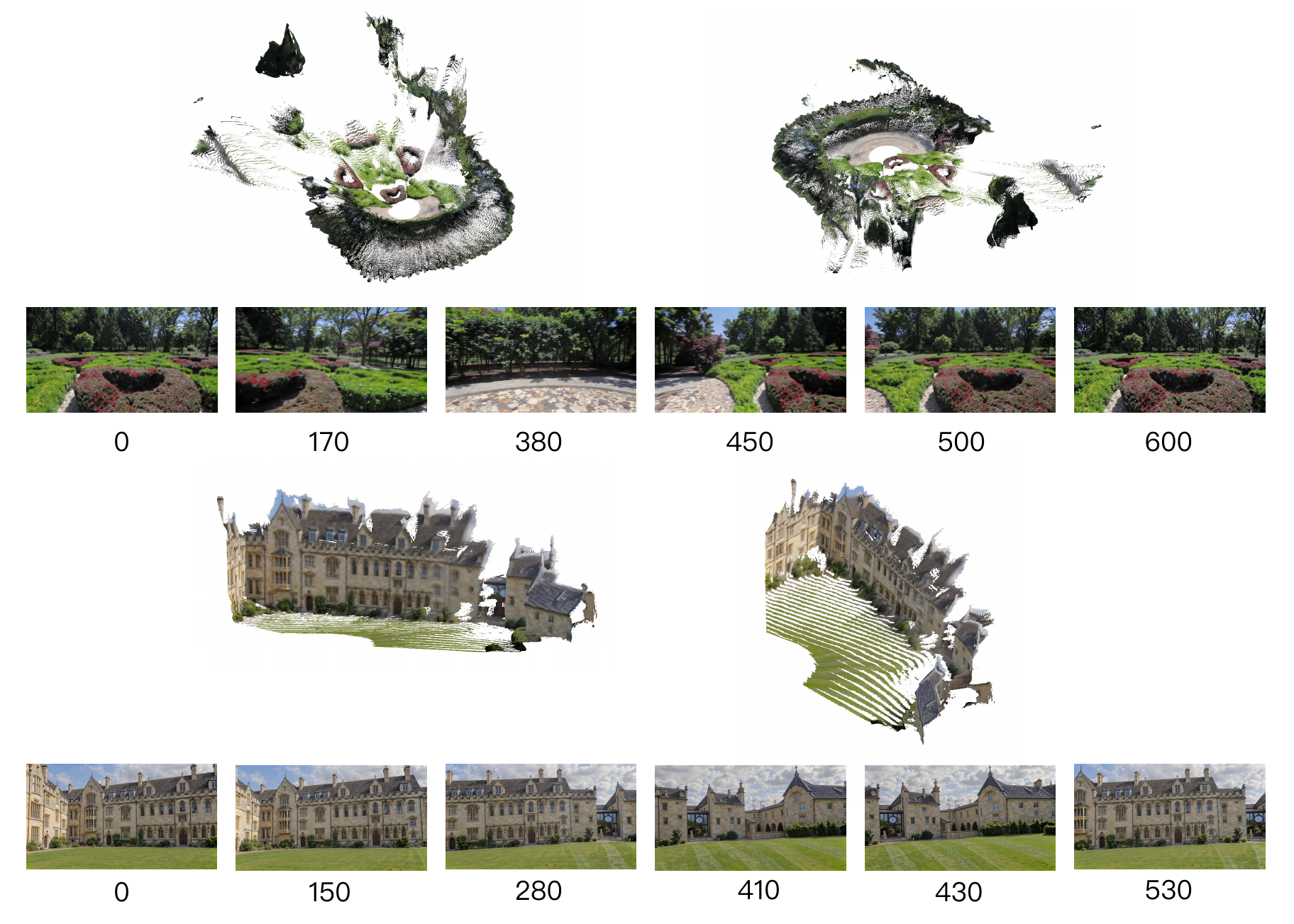}
    \caption{3D reconstruction of WorldState rollouts. We design camera trajectories that include a $360^\circ$ in-place rotation and viewpoint revisitation, and use WorldState to generate videos following these trajectories. The scene geometry and camera paths reconstructed by VGGT-Omega demonstrate that WorldState follows complex camera motion while maintaining consistent 3D structure over long-horizon generation and viewpoint revisitation.} 
\label{fig:recon}
\end{figure*}

\textbf{Long-Horizon 3D Consistency.} As shown in Fig.~\ref{fig:recon}, we further evaluate WorldState in terms of camera controllability and long-term geometric consistency. Specifically, we design camera trajectories that involve a $360^\circ$ in-place rotation and revisiting previously observed viewpoints, and use WorldState to generate videos conditioned on these trajectories. We then apply VGGT-Omega~\citep{wang2026vggtomega} to reconstruct the generated frames in 3D. The recovered scene geometry and camera paths show that WorldState can accurately follow complex camera motions while preserving coherent spatial layouts and 3D structures throughout long-horizon generation and viewpoint revisitation.

\begin{figure*}
    \centering
    \includegraphics[width=\linewidth]{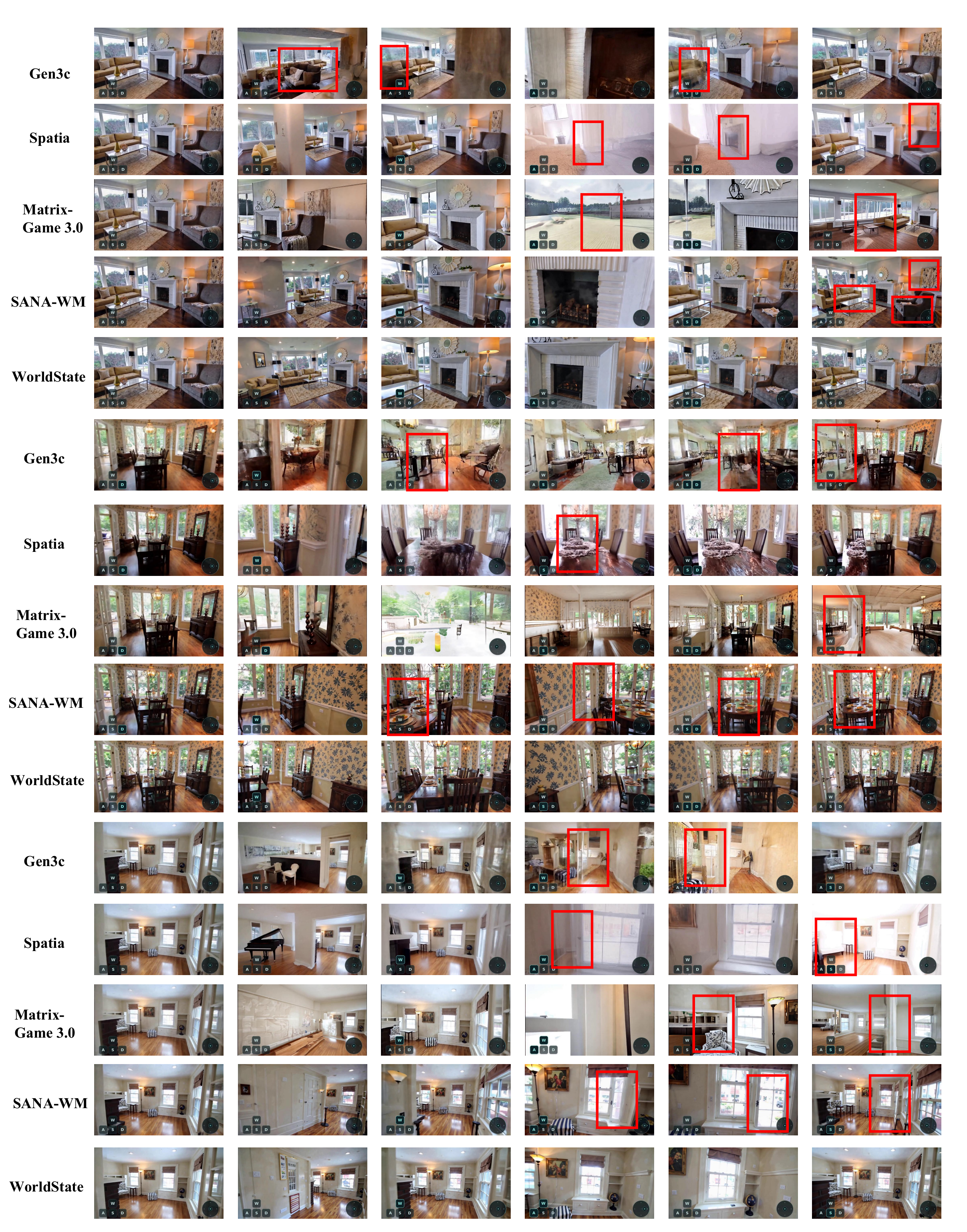}
    \caption{Additional qualitative comparison of Gen3C, Spatia,
    Matrix-Game 3.0, SANA-WM, and WorldState under long-horizon spatial
    revisit trajectories. WorldState better preserves scene structure and
    visual appearance after extended exploration and viewpoint revisitation.}
    \label{fig:additional_comparison}
\end{figure*}

\begin{figure*}
    \centering
    \includegraphics[width=\linewidth]{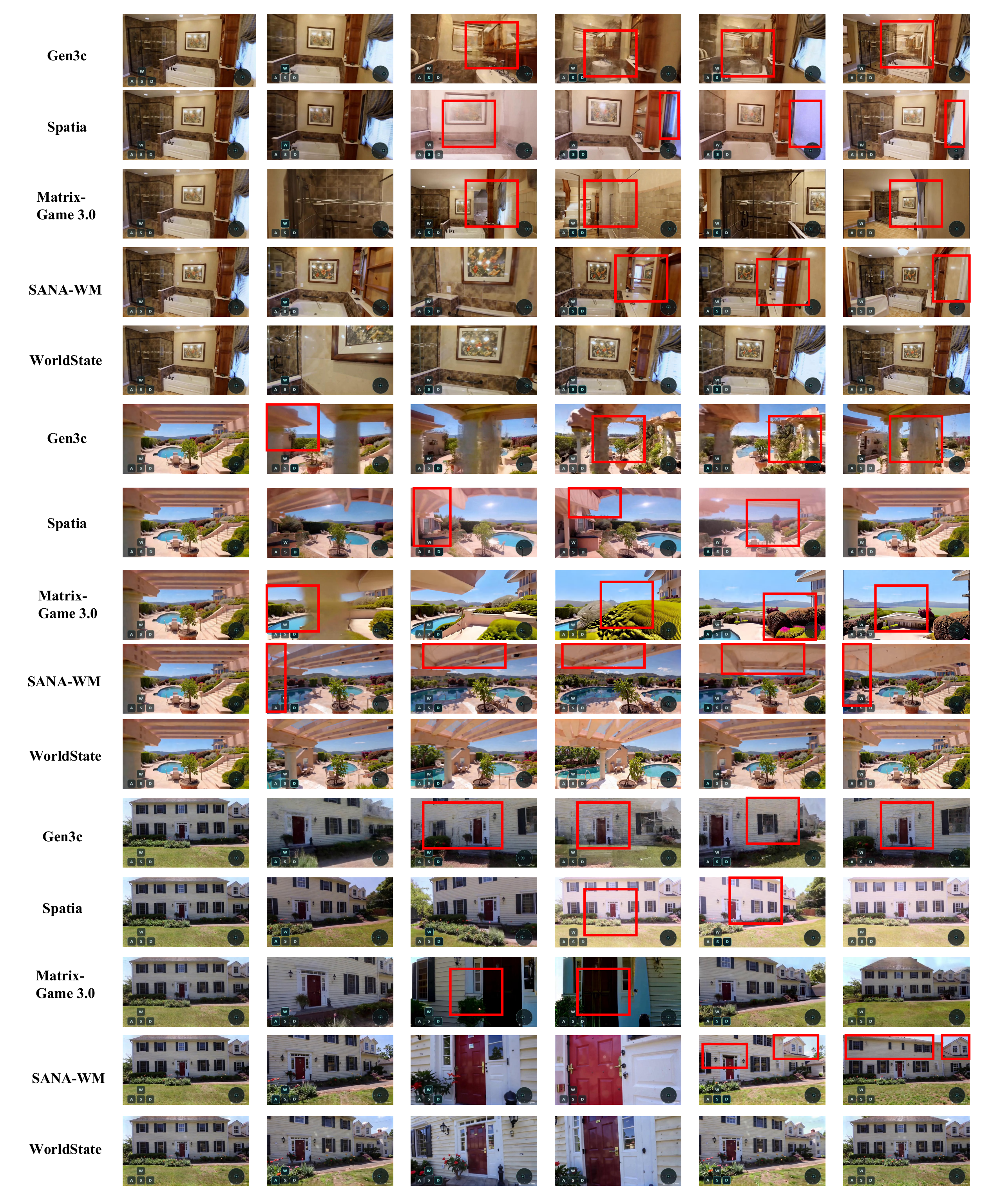}
    \caption{Additional qualitative comparison of Gen3C, Spatia,
    Matrix-Game 3.0, SANA-WM, and WorldState under long-horizon spatial
    revisit trajectories. WorldState better preserves scene structure and
    visual appearance after extended exploration and viewpoint revisitation.}
    \label{fig:additional_comparison2}
\end{figure*}

Figure~\ref{fig:additional_comparison} and ~\ref{fig:additional_comparison2} provide additional qualitative comparisons with representative explicit- and implicit-memory world models. WorldState exhibits less structural drift and better appearance consistency
when revisiting previously observed regions.

\begin{figure*}
    \centering
    \includegraphics[width=\linewidth]{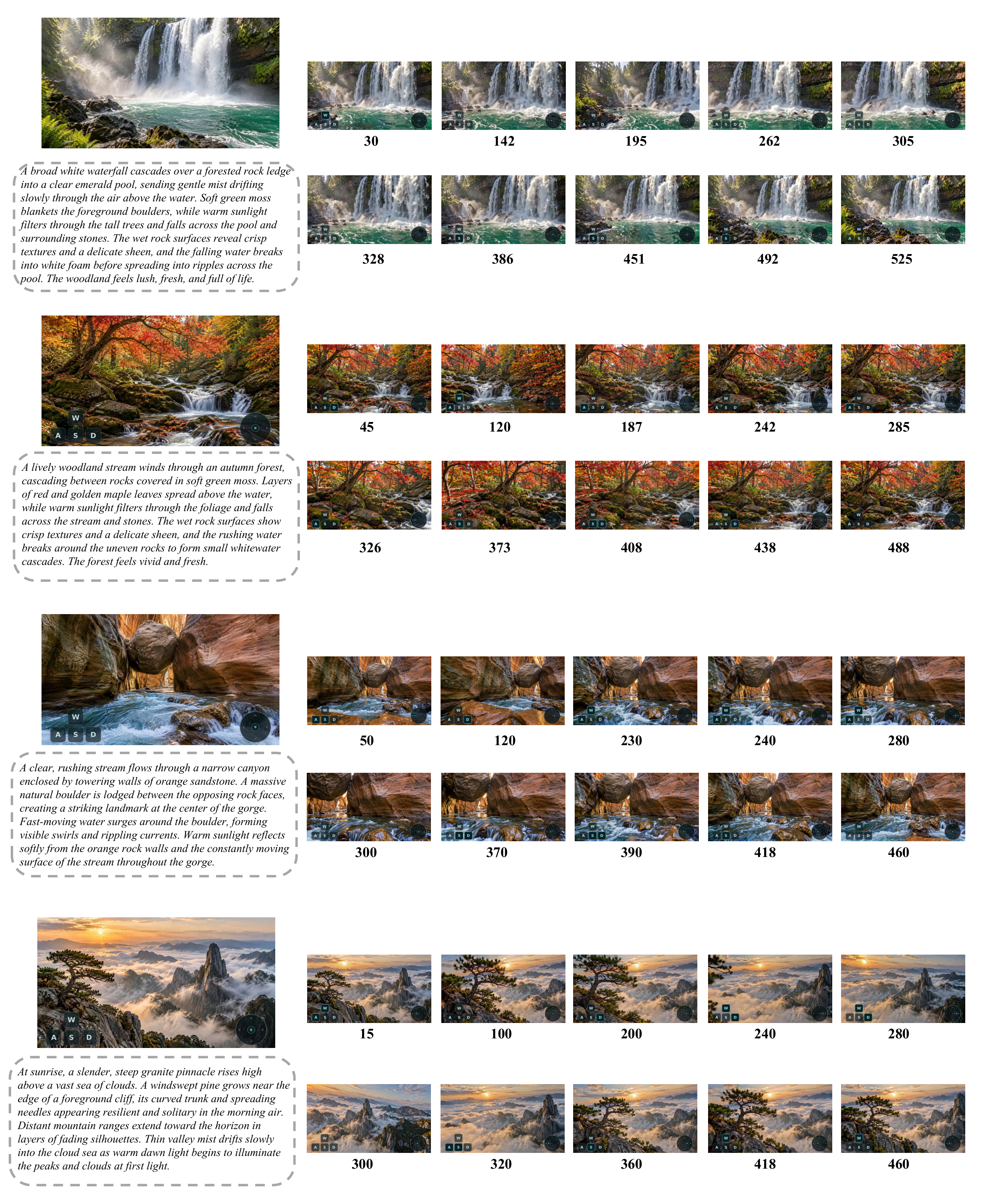}
    \caption{Additional 30--40-second generation results from WorldState.}
    \label{fig:additional_re1}
\end{figure*}

\begin{figure*}
    \centering
    \includegraphics[width=0.73\linewidth]{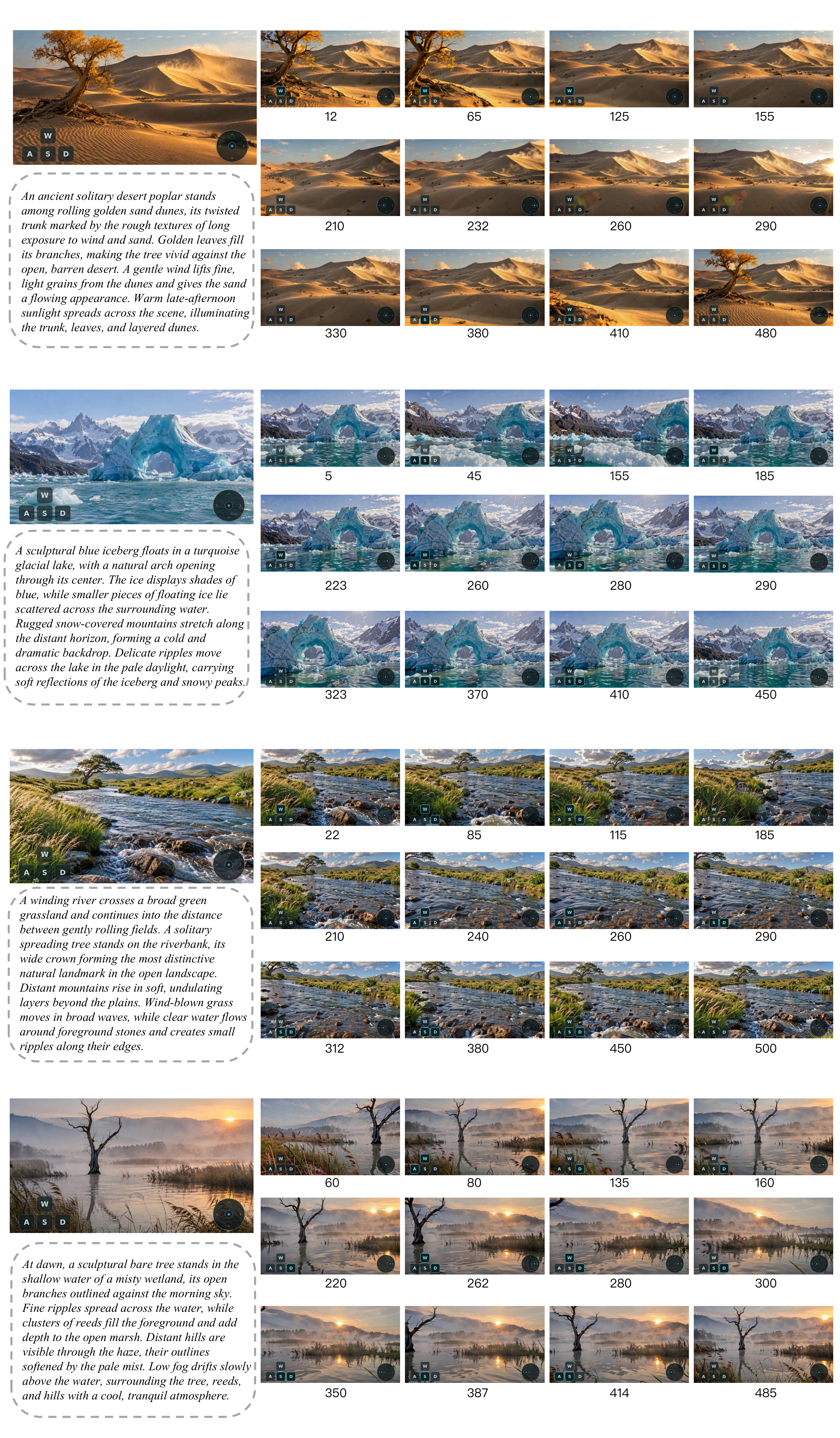}
    \caption{Additional 30--40-second generation results from WorldState.}
    \label{fig:additional_re2}
\end{figure*}

\begin{figure*}
    \centering
    \includegraphics[width=\linewidth]{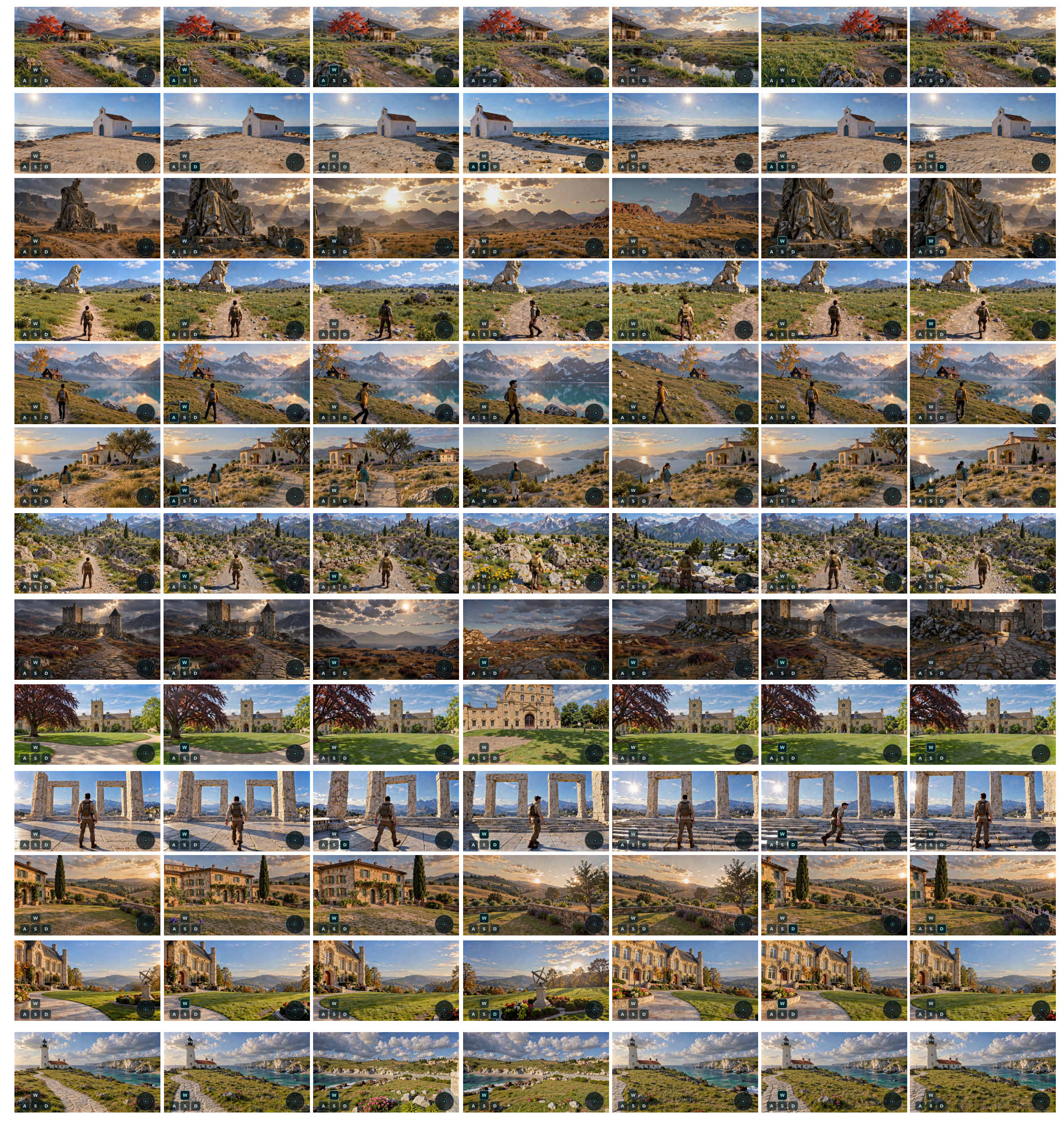}
    \caption{Additional 40--60-second generation results from WorldState.}
    \label{fig:app_more_results_control}
\end{figure*}

\textbf{More results.} Figures~\ref{fig:additional_re1} and \ref{fig:additional_re2} present
additional 30--40-second WorldState generations featuring flowing rivers,
drifting cloud layers, and swaying trees. Fig.~\ref{fig:app_more_results_control}
presents 40--60-second generations in game environments with character
interactions. Together, these results demonstrate that WorldState preserves
natural scene dynamics, coherent spatial structure, and consistent character
appearance and interactions throughout extended rollouts.

\section{Effect of the Long-Video Refiner}
\label{app:refiner}
To balance global content modeling and local visual quality, incorporating a dedicated refinement stage has become a common practice in video generation. One line of work assigns specialized roles to different models within the diffusion process. For example, LingBot-World~\citep{lingbot} follows the dual-expert architecture of Wan2.2~\citep{wan}, using high- and low-noise experts to model global structure and fine-grained details, respectively. Another line of work adopts a cascaded pipeline, in which an independent upsampler or refiner enhances the output of a base model. Movie Gen~\citep{polyak2025moviegencastmedia} employs a diffusion-based upsampler for high-resolution synthesis, LTX-2 ~\citep{ltx2} combines latent upscaling with tiled refinement to recover high-frequency details, and SANA-WM uses a long-video refiner to improve the visual quality and long-term stability of minute-long videos. Such designs allow the base model to focus on content, motion, and temporal structure, while the refinement stage repairs local structures, reduces artifacts, and enhances texture details, enabling longer and higher-quality video generation under limited training resources.

Following the two-stage generation pipeline of SANA-WM, we apply the same long-video refiner to the Stage-1 outputs after WorldState completes the generation of the full video. The refiner takes the video latents generated by WorldState, which already incorporate the camera trajectory and reference-image conditioning, and enhances them under text conditioning while retaining a clean latent anchor. The resulting latents are then decoded into the final video.

\begin{figure*}[!h]
    \centering
    \includegraphics[width=\linewidth]{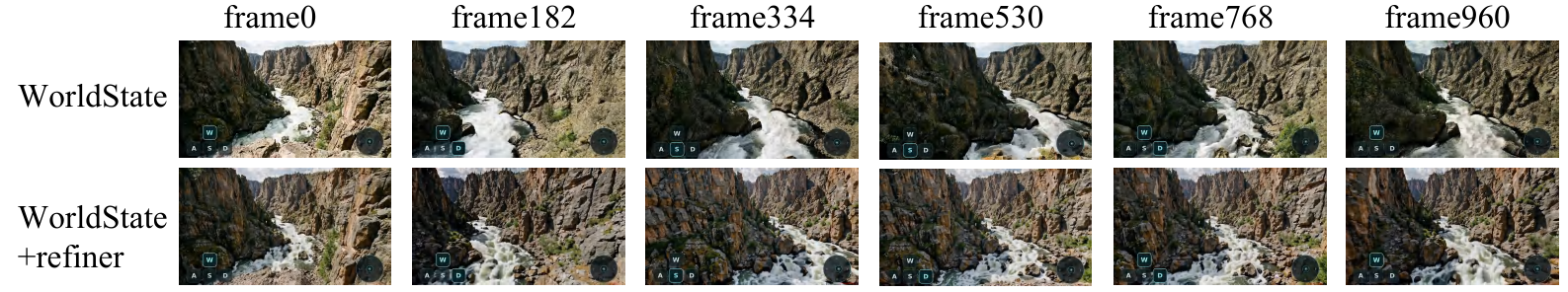}
    \caption{Visual quality comparison between WorldState and WorldState with the refiner over a 961-frame rollout. The refiner helps maintain higher visual fidelity over long horizons, reducing quality degradation as generation progresses.}
    \label{fig:refiner}
\end{figure*}

The refiner is not involved in WorldState training or in memory writing, state maintenance, and memory retrieval during autoregressive generation. WorldState is responsible for generating video content and camera motion while maintaining long-term scene consistency, whereas the refiner serves primarily as a post-generation visual enhancement module. For a fair comparison, we apply the same refiner with identical inference settings to SANA-WM and WorldState. We report results both before and after refinement to distinguish the long-term memory improvements introduced by WorldState from the visual-quality gains provided by the refiner.

Fig.~\ref{fig:refiner} shows that the refiner substantially improves the overall visual quality of WorldState outputs. After refinement, scene structures such as mountains become more complete, boundaries and textures appear sharper, and blurred regions and local artifacts in the Stage-1 outputs are reduced. The improvements are particularly evident for distant objects, complex structures, and fine-grained environmental textures.

